\documentclass{article}

\PassOptionsToPackage{numbers,square}{natbib}

\usepackage[dblblindworkshop,final]{neurips_2026}
\workshoptitle{SLMs for Agentic Systems, Paris, France, 2026}

\usepackage[utf8]{inputenc}
\usepackage[T1]{fontenc}
\usepackage{booktabs}
\usepackage{graphicx}
\usepackage{microtype}
\usepackage{amsmath}
\usepackage{enumitem}
\usepackage[hidelinks]{hyperref}
\usepackage{url}
\usepackage{natbib}
\usepackage{booktabs}       
\usepackage{amsfonts}       
\usepackage{nicefrac}       
\usepackage{microtype}      
\usepackage{xcolor} 
\setlist[itemize]{leftmargin=1.2em,itemsep=1pt,topsep=2pt,parsep=0pt}
\setlist[enumerate]{leftmargin=1.4em,itemsep=1pt,topsep=2pt,parsep=0pt}

\title{Beyond Binary Benchmarks: Telemetry-Grounded Evaluation of On-Device Computer-Using Agents}

\author{%
  Samreen Anjum$^{1,\dagger}$ \quad
  Muhammad Saad$^{1,2}$\thanks{Work done during an internship at Dell Technologies.} \quad
  Ibrahim AbuAlhaol$^{1}$ \quad
  Gwenael Poitau$^{1}$ \\[4pt]
  $^{1}$Dell Technologies \qquad $^{2}$University of Ottawa \\[2pt]
  \texttt{\{samreen.anjum, ibrahim.abualhaol, gwenael.poitau\}@dell.com} \\[2pt]
  \texttt{msaad104@uottawa.ca}
}
\begin{document}

\maketitle
{\renewcommand{\thefootnote}{\fnsymbol{footnote}}
 \footnotetext[2]{Corresponding author: \texttt{samreen.anjum@dell.com}}}
 
\begin{abstract}
Small Language Models (SLMs) are a natural component for on-device Computer-Using Agents (CUAs), keeping data local, working offline, and avoiding per-token cloud costs. Standard pass/fail benchmarks, measured on datacenter GPUs, say little about whether such agents can actually run on client hardware. We characterize the UI-TARS CUA family on OSWorld across two hardware tiers, from H100 servers to a workstation PC, using a telemetry harness that logs per-step latency, token growth, VRAM composition, and GPU utilization. Three bottlenecks emerge. Under long-context serving engines, non-weight serving state exceeds static model weights in VRAM. Re-encoding full-frame screenshots can rapidly inflate prompts, consuming a substantial portion of the context window within only a few steps. Compute is duty-cycled, with brief saturation bursts separated by multi-second idle gaps. We also derive a trace-level taxonomy of agent failure modes. Motivated by these findings, we build AgOS, an OS-integrated system pairing a 2B CUA with NPU intent routing and vector task memory, and evaluate it on a separate 30-task suite (300 trials) on a consumer AI PC. AgOS raises task success rate from 57$\%$ to 71$\%$ while cutting VLM calls by 2.0×, tokens by 2.3×, and latency by 1.8×. These results advocate for evaluating on-device agents on memory, context, and latency traces rather than success rate alone.\end{abstract}

\section{Introduction}\label{sec:intro}

Small Language Models (SLMs) are rapidly becoming the primary component for privacy-preserving, on-device agentic workflows. Among agentic paradigms, Computer-Using Agents (CUAs) represent the most demanding consumer workload: operating in a closed loop with a desktop OS, a CUA re-encodes high-resolution screenshots, conducts spatial grounding and planning, and executes physical actions (clicks, keypresses). However, while multimodal SLMs achieve strong benchmark scores on OSWorld~\cite{xie2024osworld}, evaluations remain tethered to datacenter GPUs ($80\text{-}192\text{\,GB}$ VRAM) and reported as binary pass/fail numbers, concealing critical client deployment dimensions (VRAM composition, KV-cache bounds, prefill latency, visual token inflation, and GPU utilization).


To address these limitations, we present an empirical telemetry characterization ({Study I}) and an OS-integrated system prototype ({Study II}). Our core thesis is that {on-device CUA feasibility is governed by system-level bottlenecks}, specifically visual token growth, memory composition, and duty-cycled compute, rather than raw parameter count alone. By analyzing these physical constraints on real client hardware, we establish a foundational telemetry framework for on-device agentic AI.

\vspace{10pt}
\paragraph{Contributions.}
\begin{itemize}[leftmargin=1.5em,itemsep=2pt,topsep=2pt,parsep=0pt]
  \item An auditable CUA telemetry harness logging per-step reasoning, screenshots, latencies, token trajectories, VRAM composition, and NVML GPU utilization (Sec.  \ref{sec:study1}).
  \item A datacenter-to-edge characterization across $369$ OSWorld tasks on H100 datacenter servers and trace-level characterization on an RTX 6000 Ada Dell workstation revealing inverted VRAM composition under long-context serving, visual token growth, and bursty GPU compute (Sec. \ref{sec:study1}).
  \item An OS-integrated agent architecture (\emph{AgOS}) on a consumer Dell AI PC ($\text{RTX } 4060\text{ 8\,GB VRAM} + \text{Intel NPU}$), in which the full stack of NPU intent routing, task memory, and action replay halves Vision-Language Model (VLM) calls per trial ($8.75 \rightarrow 4.30$), raising success rate (SR) from $57\%$ to $71\%$ while cutting latency by a factor of 1.8 (Sec.  \ref{sec:study2}).
  \item To facilitate future research, we release the telemetry codebase and the dataset used in Study II at: \url{https://tinyurl.com/NeurIPS2026-workshop-slm}. 

\end{itemize}
\section{Related Work}\label{sec:related}

\paragraph{Computer-Using Agents \& Multimodal SLMs.} Recent CUAs~\cite{qin2025uitars,anthropic2025computeruse,chen2025guiworld,wang2025mobileagentv2,agrawal2025agents,hong2024cogagent,wu2024oscopilot,zheng2024seeact,yang2024appagent} unify perception, spatial grounding, and action generation within native VLMs. Models such as UI-TARS~\cite{qin2025uitars} condition on multi-screenshot visual histories to ground coordinate predictions. While smaller variants ($2\text{-}7\text{B}$) demonstrate strong spatial grounding, their execution characteristics under consumer edge constraints remain largely unmeasured.
\vspace{-8pt}
\paragraph{CUA Benchmarks \& Telemetry.} Benchmark environments such as OSWorld~\cite{xie2024osworld, yuan26osworld2}, and others~\cite{he2024webvoyager, deng2024mind2web, jimenez2024swebench} evaluate agentic capabilities in complex environments but primarily emphasize task success rather than deployment costs such as memory footprint, latency, visual-context growth, and hardware utilization. We complement these benchmarks with a granular telemetry harness that records physical system metrics at each agent step. While prior work on efficient LLM serving and compression~\cite{kwon2023vllm,lin2023awq,xiao2023smoothquant} largely targets text-centric workloads, we study the distinct characteristics of CUAs, including image-heavy prompts, short action decodes, and OS interaction latency.
Closest to our latency analysis, OSWorld-Human~\cite{abhyankar2025osworldhuman} studies the temporal performance of 16 CUAs on OSWorld, finding that large model calls dominate end-to-end latency and that later steps can take up to $3\times$ longer than early ones; our prompt-latency results (Fig.~\ref{fig:promptaction}) are consistent with this. We extend this line of work from latency to physical resource telemetry (VRAM composition, visual-token growth, and GPU duty cycling) and from datacenter GPUs to workstation hardware, and evaluate a system prototype on consumer hardware.
Prior GUI-agent work~\cite{wu2024oscopilot} explored memory-driven self-improvement and task reuse. AgOS instead focuses on edge system integration, combining NPU-based intent routing with vector task memory and action replay, roughly halving VLM invocations per task.


\section{Study I: Characterization from Datacenter to Edge}\label{sec:study1}

Study I characterizes the CUA workload transition from datacenter servers to edge workstations to disentangle algorithmic capability from physical hardware limits.\footnote{Running the $7\text{B}$ and $72\text{B}$ models on datacenter GPUs, where memory and compute are not limiting, separates failures intrinsic to the model and the CUA visual workload from constraints introduced by client hardware.}

\vspace{-4pt}
\subsection{Experimental Setup \& Telemetry Harness}

\paragraph{Phase I: Datacenter Baseline Tier.} Evaluated on a Dell PowerEdge XE9680 server equipped with $\text{NVIDIA H100 (80\,GB SXM5)}$ GPUs across the $369$-task OSWorld benchmark~\cite{xie2024osworld}. We select the UI-TARS family~\cite{qin2025uitars} as our benchmark target because it represents a pioneering open-source native CUA architecture, providing end-to-end visual grounding across multiple parameter scales (UI-TARS-1.5-7B, 7B-DPO, and 72B-DPO). We augmented OSWorld with a telemetry harness that synchronously records per-step hardware and execution metrics via NVML~\cite{nvidia-nvml} upon each model invocation (logging thoughts, actions, latencies, tokens, VRAM, and GPU utilization).\footnote{OSWorld parameters were set to defaults, with thought language configured to English. Step budget: 15 steps per task. }
\vspace{-8pt}
\paragraph{Phase II: Workstation AI PC Tier.} Hosted locally on a Dell workstation equipped with a single NVIDIA RTX 6000 Ada ($48\text{\,GB}$ VRAM)~\cite{nvidia-rtx6000} on Windows 11. The telemetry harness orchestrates execution via a Streamlit client, PyAutoGUI action execution, and vLLM configured with \texttt{--gpu-memory-utilization 0.9} ($43.2\text{\,GB}$ memory budget)\footnote{This is the utilization ceiling vLLM is configured to use, not a measurement of memory actually resident during serving; see Phase~II Results below for measured values.} and \texttt{--limit-mm-per-prompt \{"image":10\}} (10-screenshot sliding history cap).

\subsection{Phase I Results: Datacenter Baseline on H100}
\begin{table}[t]
\centering
\small
\caption{Domain-wise SR \% and median step latency on $\text{H100}$ across 369 OSWorld tasks.}
\label{tab:h100_combined}
\begin{tabular}{lrrrrrr}
\toprule
Domain & \multicolumn{3}{c}{SR (\%)} & \multicolumn{3}{c}{Median Latency (s)} \\
\cmidrule(lr){2-4}\cmidrule(lr){5-7}
& 72B-DPO & 1.5-7B & 7B-DPO & 72B-DPO & 1.5-7B & 7B-DPO \\
\midrule
Office suite (n=117)      & 10.4 & \textbf{13.7} & 9.4 & 13.6 & \textbf{7.4} & 9.1 \\
GUI-heavy (n=127)         & \textbf{29.9} & 22.8 & 21.4 & 13.1 & \textbf{6.9} & 8.5 \\
System control (n=24)    & 20.8 & \textbf{25.0} & 12.5 & 11.9 & \textbf{6.2} & 7.3 \\
Multi-apps (n=101)        & \textbf{5.1}  & 4.0  & 3.6  & 13.8 & \textbf{7.2} & 9.1 \\
\midrule
\textbf{Overall}  (n=369) & \textbf{16.33} & 14.91 & 12.13 & 13.4 & \textbf{7.1} & 8.8 \\
\bottomrule
\end{tabular}
\end{table}
\begin{figure}[t]
\centering
\includegraphics[width=0.9\linewidth]{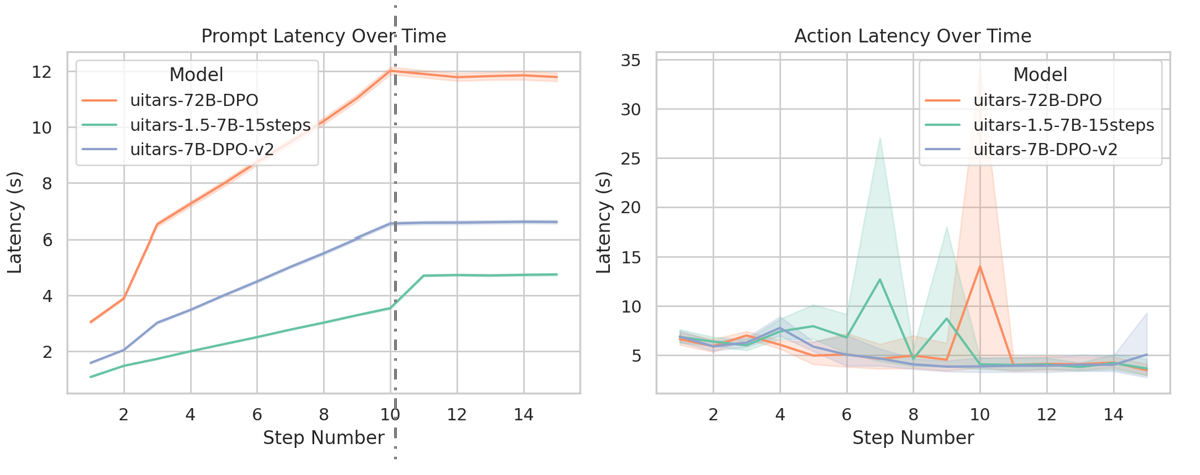}
\caption{Prompt latency (left) and action latency (right) for UI-TARS models on H100 across OSWorld tasks. Prompt latency grows with model size and accumulated visual context, while action latency is environment-driven and largely independent of model scale.}
\label{fig:promptaction}
\end{figure}
\paragraph{Domain Performance \& Algorithmic Reasoning.} Across OSWorld, model scale does not dictate task success (Table~\ref{tab:h100_combined}).\footnote{Reproduced OSWorld SR may differ from original published leaderboard claims due to environmental variations, including serving infrastructure settings, desktop OS environment state configurations, and non-deterministic execution.} While UI-TARS-72B-DPO leads overall ($16.33\%$ SR), UI-TARS-1.5-7B outperforms it in structured Office tasks ($13.7\%$ vs.\ $10.4\%$) at lower latency ($7.4\text{\,s}$ vs.\ $13.6\text{\,s}$). One plausible explanation for this inversion is the explicit thought-before-action planning introduced in UI-TARS 1.5. Multi-application tasks (\texttt{multi\_apps}) remain hardest for all models ($3.6\text{-}5.1\%$ SR).
\vspace{-8pt}
\paragraph{Latency Component Breakdown.} Decomposing step time reveals that prompt prefill latency grows with both model size and accumulated visual context (Figure~\ref{fig:promptaction}), whereas action latency is model-independent and OS-governed. Per-step trace logging also reveals that many benchmark "failures" are artificial step-budget truncations, where agents formulate the correct final action in thought text right as the step limit expires.

\subsection{Phase II Results: On-Device Workstation Telemetry}

\paragraph{Inverted VRAM Composition.} On-device memory allocation challenges standard LLM sizing assumptions. Observed GPU memory during serving is $34.0\text{\,GB}$ ($71\%$ of the card; dedicated GPU memory in Windows Task Manager), below the $43.2\text{\,GB}$ vLLM budget: vLLM sizes its KV-cache pool from this budget after reserving the weights and profiling-time peak memory, which the traced workload does not fully use. Model weights ($15.6\text{\,GB}$) account for only $46\%$ of this footprint (Table~\ref{tab:vram}); the other $54\%$ ($18.4\text{\,GB}$) is non-weight serving state, namely the pre-allocated KV-cache pool ($10.3\text{\,GB}$) plus $8.1\text{\,GB}$ of activations, CUDA graphs, and runtime buffers. Weights and the KV pool are read from the vLLM engine log; the $8.1\text{\,GB}$ is the unattributed residual. The pool holds 193,040 tokens ($1.51\times$ concurrency at $128\text{\,K}$), so a single $128\text{\,K}$ request occupies $\approx 6.8\text{\,GB}$. Because pool size is set by the memory-utilization target rather than request length, locating where context memory overtakes weights requires a context-length sweep, which we leave to future work. VRAM requirements for edge CUAs therefore depend on context capacity and serving configuration, not parameter count alone.

\begin{table}[t]
\centering
\small
\caption{VRAM composition for UI-TARS-1.5-7B on RTX 6000 Ada ($48\text{\,GB}$) under a $128\text{\,K}$-context vLLM configuration. Percentages reflect shares of the 34 GB total active GPU memory, demonstrating that non-weight serving state (54$\%$) dominates static model weights (46$\%$) under this configuration.}
\label{tab:vram}
\begin{tabular}{lrr}
\toprule
Memory Component & Footprint (GB) & Share of Active Memory (\%) \\
\midrule
\textbf{Static Model Weights} & \textbf{15.6} & \textbf{46\%} \\
\midrule
KV-Cache Pool (193,040 tokens) & 10.3 & 30\% \\
Activations, CUDA Graphs \& Buffers (residual) & 8.1 & 24\% \\
\textbf{Non-Weight Serving State (Subtotal)} & \textbf{18.4} & \textbf{54\%} \\
\midrule
\textbf{Total Active Memory Consumed} & \textbf{34.0} & \textbf{100\%} (71\% of card) \\
\bottomrule
\end{tabular}
\end{table}

\begin{figure}[b]
\centering
\includegraphics[width=\linewidth]{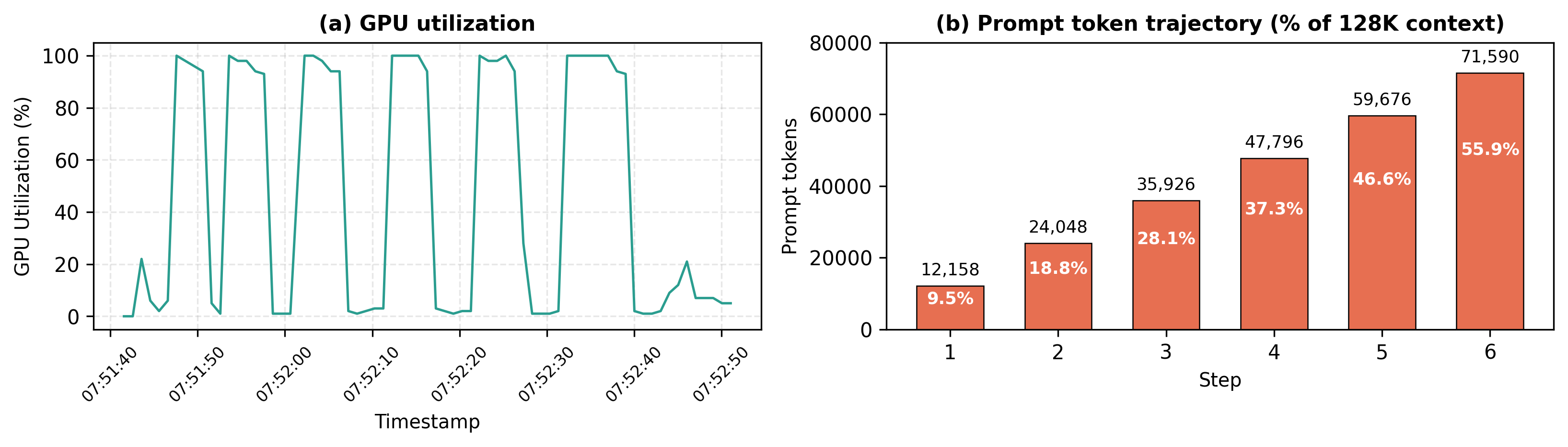}
\caption{(a) GPU compute shows brief $\sim 100\%$ bursts followed by multi-second idle gaps; (b) Prompt tokens expand by $\approx 11.9\text{K tokens/step}$ for UI-TARS-1.5-7B on RTX 6000 Ada.}
\label{fig:util}
\end{figure}

\vspace{-8pt}
\paragraph{Visual History Dominates Token Growth.} In CUA workloads, prompt token growth is dominated by image re-encoding. For example, Figure~\ref{fig:util}b traces prompt token growth during a $6$-step task ("open calculator"), where each step adds $\approx 11.9\text{K prompt tokens}$ due to full-resolution screenshot re-encoding, while completion text remains small ($\sim100\text{ tokens}$). Within $6$ steps, prompt size consumes $56\%$ of the $128\text{\,K}$ context window. To avoid out-of-memory (OOM) crashes, our serving configuration caps the history at a $10$-screenshot sliding window (Sec 3.1). On smaller GPUs, where VRAM constraints may necessitate shorter context windows, the measured $11.9\text{K tokens/step}$ would leave room for only $\sim 2$ historical screenshots at a $32\text{K}$ context length. These findings suggest that visual context economy may be as important an optimization target as weight quantization, motivating systematic comparisons with quantized baselines in future work. 

\vspace{-8pt}
\paragraph{Bursty GPU Utilization and Idle System Gaps.} Continuous NVML sampling reveals a duty-cycled compute profile (Figure~\ref{fig:util}a). Each CUA step triggers an intense $\sim100\%$ GPU compute burst during visual prefill and generation, followed by idle intervals while PyAutoGUI executes actions and the desktop GUI re-renders. This duty-cycled profile suggests potential headroom for background scheduling; the $71\%$ memory occupancy is likely to be the binding constraint for co-execution.
\vspace{-8pt}
\paragraph{Telemetry-Grounded Failure Taxonomy.} Through visual analysis of paired thought-action-telemetry traces, we identify four illustrative failure mechanisms observed across failed trajectories:
{(1) Prompt Underspecification}: Vague prompts (e.g., "Open Calculator" vs.\ "Open Start Menu and search Calculator") cause agents to attempt blind spatial clicks or invalid shortcuts, adding $5\text{-}8$ redundant steps (\emph{trace signature}: high step counts with static screenshots).
{(2) Thought-Action Inconsistency}: The agent's natural-language thought correctly identifies an error (e.g., "File save failed, retrying"), but the emitted action repeats the exact failing coordinate (\emph{trace signature}: step $N+1$ premise contradicts step $N$ action post-condition).
{(3) Grounding Fragility}: Coordinate predictions fail under non-standard display scaling or disabled UI elements (\emph{trace signature}: consecutive identical coordinate clicks with invariant screen hashes).
{(4) Stateless Trajectory Instability}: Identical task prompts yield divergent trajectories across runs, repeating trial-and-error mistakes across sessions (\emph{trace signature}: high trajectory variance across identical initial state conditions).
This taxonomy is a preliminary qualitative analysis, drawn from manual inspection of failed traces. The categories are not mutually exclusive, and we do not report prevalence counts. Each maps to a concrete trace signature and potential remedy (e.g.,
clearer prompts, thought-action cross-checks, robust grounding, persistent memory). Quantifying prevalence from these signatures is a natural next step. 

\section{Study II: OS-Integrated 2B CUA on Consumer Hardware}\label{sec:study2}

Study II takes an initial system-level step toward more efficient, OS-integrated edge agents. We evaluate a prototype co-designed architecture (\textbf{AgOS}, short for \emph{Agentic OS layer}) on constrained consumer hardware, investigating whether pairing a lightweight $2\text{B}$-parameter CUA with NPU intent routing and OS task memory outperforms a baseline that invokes the VLM at every step.

Of note, Study~II is not a controlled continuation of Study~I. It changes the model (UI-TARS-1.5-7B to MAI-UI-2B, which fits the 8\,GB VRAM budget), the hardware (workstation to consumer AI PC), and the benchmark (OSWorld to a 30-workflow suite run with repeated trials, which memory and replay require). Study~I therefore motivates which costs to target, and Study~II takes a first step toward testing whether a design built around those costs pays off in practice, on more constrained hardware. Profiling AgOS with an extended telemetry harness is a promising next step for this line of work.
\begin{figure}[t]
\centering
\includegraphics[width=\linewidth]{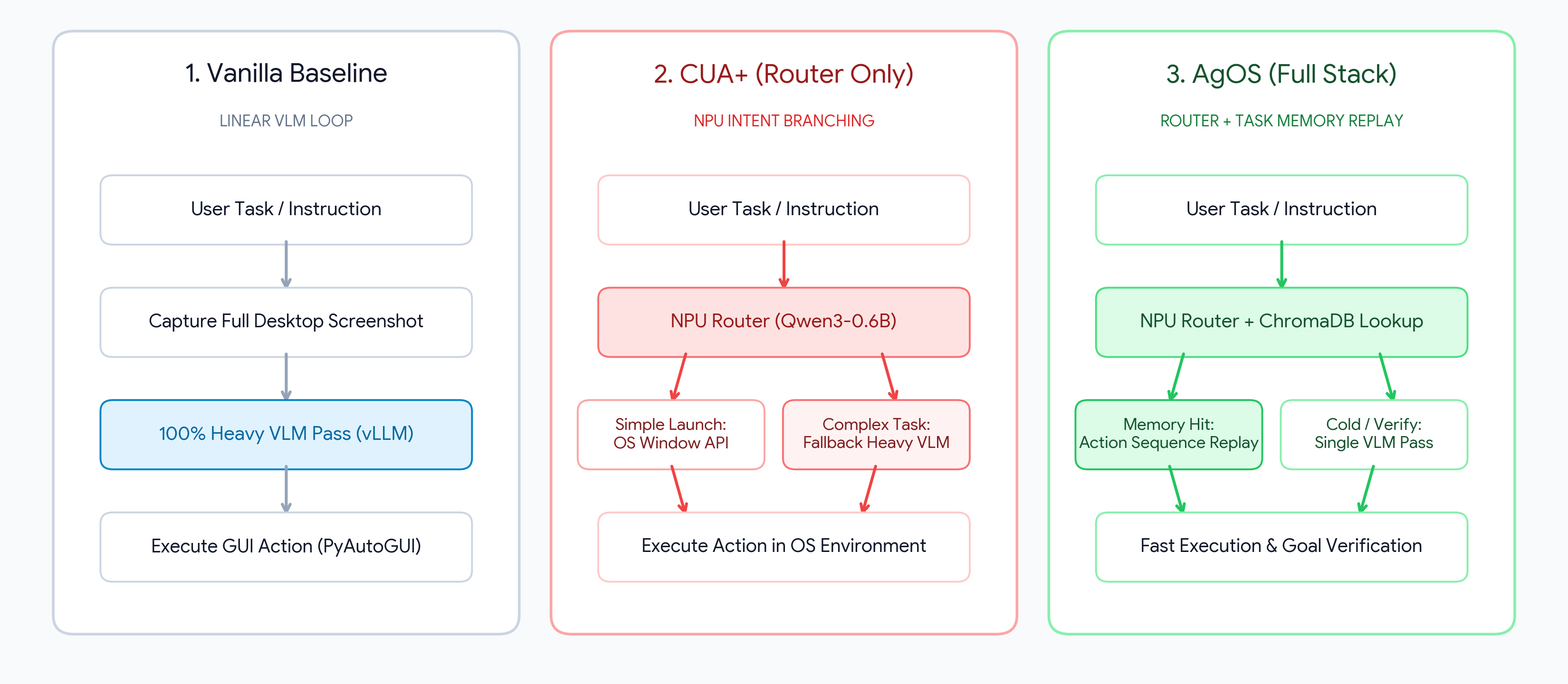}
\caption{Study II deployment arms: (1) \emph{Vanilla} runs the full VLM every step; (2) \emph{CUA+} adds an NPU router; (3) \emph{AgOS} adds router+memory+replay.}
\label{fig:workflow}
\end{figure}

\vspace{-8pt}
\subsection{Experimental Setup \& 3-Arm Architecture}

Study II evaluates AgOS on a constrained consumer Dell AIPC featuring an NVIDIA RTX 4060 ($8\text{\,GB}$ VRAM)~\cite{nvidia-rtx4060}, an Intel Core Ultra (Meteor Lake) processor with an integrated $\text{Intel NPU}$, and 32\,GB RAM. 
We compare three deployment arms using $\text{MAI-UI-2B}$~\cite{mai-ui-2b} served via vLLM (Fig.~\ref{fig:workflow}):
\begin{itemize}[leftmargin=1.5em,itemsep=2pt,topsep=2pt,parsep=0pt]
  \item \textbf{Vanilla Baseline}: Standard VLM loop with no routing or memory: every step captures a screenshot and invokes the VLM via vLLM on the GPU.
  \item \textbf{CUA+ (Router Only)}: Introduces an NPU-hosted $\text{Qwen3-0.6B INT4}$~\cite{qwen3} router executed via OpenVINO GenAI~\cite{openvino} that classifies each instruction before the VLM is called and is designed to handle simple app launches deterministically through OS window APIs, although in our runs this path did not reduce VLM calls on app launches (Section \ref{sec:study2results}); no task memory.
  \item \textbf{AgOS (Router + Memory + Replay)}: Full system stack adding a ChromaDB~\cite{chromadb} vector task memory store, used in two modes: retrieved past trajectories are added to the VLM prompt as guidance, and on recurring or sub-goal matched tasks, AgOS replays stored GUI action trajectories, reducing but not eliminating calls to the $2\text{B}$ VLM. The memory store is wiped before each pass's first trial and retained through trials 2-5, so a pass's first trial has no entry for its own workflow - though it can still retrieve one from a different workflow run earlier in the same pass.
\end{itemize}

Dataset spans $30$ test workflows: 29 across 8 categories (app launch, app edit, factual search, web navigation, system configuration, files, cross-app, infeasible) plus one paraphrased repeat testing retrieval on reworded instructions (Appendix~\ref{app:tasks}, Table~\ref{tab:tasks}). Each workflow runs $10$ times per arm across two five-trial passes ($300$ trials per arm); task order is fixed, decoding greedy.


Success is graded automatically per task (e.g., OCR match, process or window present, registry value, file or directory exists); we record SR, VLM calls, total tokens, wall-clock latency, and replay usage. Vanilla calls the VLM every step; AgOS can instead complete a step via its router or a replayed action.
Because the harness logs executed actions rather than steps, including bookkeeping actions that never invoke the VLM, logged counts can exceed the nominal step budget, so we use VLM calls per trial, not steps, as our efficiency measure. We report pooled results and, in Table~\ref{tab:split}, results split by trial position (first vs.\ later) and with replay workflows excluded.
 \vspace{-4pt}
\subsection{Results \& Analysis}\label{sec:study2results}

\begin{figure}[t]
\centering
\includegraphics[width=0.95\linewidth]{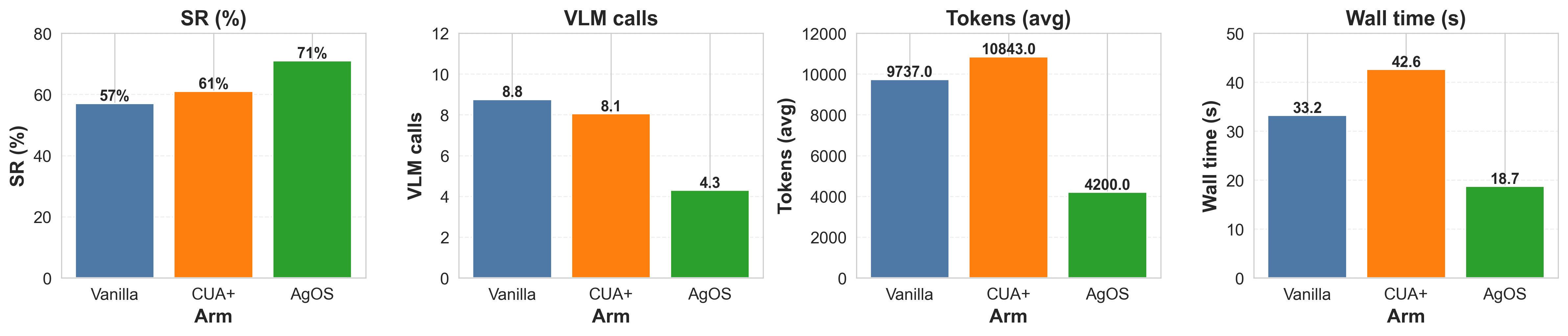}
\caption{AgOS achieves the highest SR ($71\%$) across $300$ evaluation trials on an RTX 4060 ($8\text{\,GB}$ VRAM) consumer AI PC while reducing VLM calls, tokens, and wall-clock latency. Values are means over 300 trials per arm with both passes pooled; Table~\ref{tab:split} breaks results down by trial position.}
\label{fig:study2}
\end{figure}

\paragraph{Primary System Comparison.} As shown in Figure~\ref{fig:study2}, AgOS achieves 71.0$\%$ vs.\ 57.0$\%$ for Vanilla and 61.0$\%$ for CUA+. A pooled two-proportion z-test of AgOS vs.\ Vanilla (z$\approx$3.57, p<0.001) treats all 300 trials as independent. Because trials are clustered within 30 workflows, we also use per-workflow SR as the unit of observation (Table~\ref{tab:stats}). This analysis confirms the effect: AgOS gains $+14.0$ points over Vanilla (two-sided exact Wilcoxon signed-rank  $p<0.0001$) and $+10.0$ points over CUA+ ($p=0.0005$), with zero differences excluded before ranking. AgOS outperforms Vanilla on 20 workflows, tied on 8, and worse on 2. With routing, memory, and replay combined, AgOS reduces VLM calls by $2.0\times$ relative to Vanilla ($4.30$ vs.\ $8.75$) and $1.9\times$ relative to CUA+ ($4.30$ vs.\ $8.05$), reduces token consumption by $2.3\times$, and achieves a $1.8\times$ wall-clock speedup over Vanilla.

\begin{table}[t]
\centering
\begin{minipage}[t]{0.47\linewidth}
\centering
\scriptsize
\caption{SR (\%) by trial subset. First = trial 1 of each pass (no same-workflow memory); later = trials 2--5. ``Excl.\ replay'' removes the 4 workflows where full replay ever fired.}
\label{tab:split}
\begin{tabular}{lrrrr}
\toprule
Subset & $n$ & Van. & CUA+ & AgOS \\
\midrule
First trial & 60 & 65.0 & 61.7 & \textbf{75.0} \\
Later trials & 240 & 55.0 & 60.8 & \textbf{70.0} \\
Excl.\ replay & 260 & 53.1 & 56.5 & \textbf{66.5} \\
\midrule
Pooled & 300 & 57.0 & 61.0 & \textbf{71.0} \\
\bottomrule
\end{tabular}
\end{minipage}%
\hfill
\begin{minipage}[t]{0.50\linewidth}
\centering
\scriptsize
\caption{Workflow-level paired comparison across 30 workflows. Values report AgOS minus baseline differences; 95$\%$ confidence intervals are percentile bootstrap intervals over workflows.}
\label{tab:stats}
\setlength{\tabcolsep}{1pt}
\begin{tabular}{lrr}
\toprule
Metric & $\Delta$ vs.\ Vanilla & $\Delta$ vs.\ CUA+ \\
\midrule
SR (pp) & $+14.0\,[9.0,19.3]$ & $+10.0\,[5.3,15.0]$ \\
VLM calls & $-4.45\,[-4.75,-4.15]$ & $-3.75\,[-3.98,-3.52]$ \\
Tokens & $-5537\,[-6056,-5009]$ & $-6643\,[-7350,-5942]$ \\
Wall time (s) & $-14.5\,[-16.4,-12.6]$ & $-23.9\,[-27.6,-20.3]$ \\
\bottomrule
\end{tabular}
\end{minipage}
\end{table}


 \vspace{-8pt}
\paragraph{Router-Only: A Small SR Gain at an Efficiency Cost.} The CUA+ arm shows that intent routing alone does not pay off in efficiency on client hardware. CUA+ improves SR modestly ($+4.0$ points at the workflow level; better on 10 workflows, worse on none; exact Wilcoxon $p=0.002$) and slightly reduces VLM calls ($8.05$ vs.\ $8.75$), but its total execution time increases by $28\%$ ($42.6\text{\,s}$ vs.\ $33.2\text{\,s}$) and token consumption rises by $11\%$ to $10{,}843$ ($\approx$1.35K vs.\ $\approx$1.11K tokens per VLM call). This overhead is consistent with the router's per-step classification and with router output added to the VLM prompt ($\approx$220 more input tokens per call than Vanilla), but our logs do not record router tokens or NPU latency, so the router's cost is not measured directly. On app launches, CUA+ used as many VLM calls as Vanilla (3.24 per trial), and its deterministic launch path never appears in the route logs; without task memory to skip later VLM steps, routing did not recover its cost.
 \vspace{-8pt}
\paragraph{Task Memory \& Action Replay.} AgOS adds two memory modes on top of the router: memory guidance for prompt prefill (80 trials that called the VLM) and full action replay ($10.7\%$ overall, 32/300; $80\%$ on the four repeating workflows). Replay executes stored OS actions directly but does not eliminate VLM use, averaging $2.4$ calls per replayed trial vs.\ $7.4$ for Vanilla on the same workflows. The gain does not depend on replay: excluding the four replay workflows, AgOS still reaches $66.5\%$ vs.\ $53.1\%$ (Vanilla), and on the first trial of each pass, before any same-workflow memory exists, it reaches $75.0\%$ vs.\ $65.0\%$ (Table~\ref{tab:split}; the workflow-level comparison is underpowered, $p=0.11$). Because routing also differed between arms (AgOS's zero-VLM app launches come from its launch path, which did not reduce VLM calls in CUA+), the AgOS--CUA+ gap cannot be attributed to memory alone. Finally, MAI-UI-2B prompts are small ($\approx$1.1K tokens per VLM call, vs.\ the $\approx$11.9K tokens/step growth of UI-TARS in Section~\ref{sec:study1}), so the $2.3\times$ token reduction comes mainly from issuing $2.0\times$ fewer VLM calls (tokens per call fall only $\approx$12\%) rather than from avoiding context growth; this is consistent with, but does not directly test, the Study~I visual-token bottleneck.
 \vspace{-8pt}
\section{Discussion}\label{sec:discussion}

\paragraph{Deployment Guidance for Edge SLMs.} Our findings yield three working heuristics for edge CUA deployment:
{(1) Model Scale vs.\ Context Horizon}: We hypothesize that under a fixed VRAM budget, context capacity may trade off favorably against parameter scale; testing this trade-off on matched client tasks is an important direction for future work.
{(2) Perception Compression vs.\ Weight Quantization}: Because visual token re-encoding dominates prompt growth, we hypothesize that perception compression (crop caching, region differential encoding, dynamic frame-skipping) is complementary to weight quantization; evaluating this trade-off requires quantized and perception-compressed arms.
{(3) Accelerator Co-Design}: The duty-cycled compute profile (GPU bursts separated by idle gaps) suggests potential headroom for background scheduling, although the $71\%$ memory occupancy we measure is likely to be the binding constraint for co-execution.

\vspace{-8pt}
\paragraph{Broader Impact \& Safety.} Transitioning agents on-device enhances user privacy, enables offline autonomy, and eliminates cloud API costs. However, autonomous GUI interaction introduces risks of unintended desktop side effects; co-designed architectures like AgOS could mitigate these risks (e.g., through post-condition checks). 

 \vspace{-8pt}
\paragraph{Limitations.} 
While this work establishes foundational telemetry and system benchmarks, both studies have specific limitations. In Study~I, all evaluations use a fixed 15-step budget, so some reported failures reflect step-budget exhaustion rather than intrinsic model incapability. The results in Table~\ref{tab:h100_combined} lack confidence intervals, and Study~I evaluates a single model family (UI-TARS) with one serving stack (vLLM); whether the observed VRAM and token-growth patterns generalize to other CUAs remains untested. Some deployment estimates (e.g., screenshot capacity on smaller GPUs) are extrapolated from measured token growth rather than measured directly. In Study~II, evaluation spans 900 trials (300 per arm) across 30 self-authored workflows on a single consumer GPU/NPU system, which may introduce selection bias, and full replay applies to only 4 of the 30 workflows. Study~II reports aggregate tokens, VLM calls, and latency, but not the per-step VRAM composition or token trajectories measured in Study~I; together with the change of model, hardware, and benchmark, this makes the link between the two studies motivational rather than causal. The three Study~II arms do not isolate the router's contribution (there is no memory-only or rule-based-router arm), the router's dispatch paths differ between the CUA+ and AgOS logs, and router and NPU costs are not logged separately.
Finally, comparison against weight-quantization (e.g., INT4/AWQ) and perception-compression baselines would more directly test the visual-context-economy hypothesis of Section 3 and remains a valuable direction for future work.

\vspace{-4pt}
\section{Conclusion}\label{sec:conclusion}
\vspace{-8pt}
We present a telemetry-grounded characterization of  modern CUAs across datacenter and edge hardware, demonstrating that binary benchmarks obscure key physical constraints: non-weight serving allocations that rival model weights under long-context serving, rapid visual-token growth, and duty-cycled compute. On a consumer AI PC, integrating a $2\text{B}$ SLM agent with NPU intent routing, task memory, and action replay (AgOS) raises task SR from $57\%$ to $71\%$ on our 30-workflow suite while reducing VLM calls, token overhead, and execution latency. These results suggest that system-level context economy is a promising optimization lever for on-device SLM agents.


\clearpage
\appendix
\section*{Appendix}
\section{Study II Workflow Suite}\label{app:tasks}

\begin{sloppypar}
Table~\ref{tab:tasks} lists the 30 Study~II workflows with their step budget, automated grader, per-arm SR over 10 trials, and the number of AgOS trials that used full action replay. Full replay fires on only four workflows; \texttt{ceo\_microsoft\_paraphrase} is a reworded version of \texttt{ceo\_microsoft} included to test retrieval on a paraphrased instruction, and it did not trigger replay. Four feasible workflows (\texttt{paint\_line}, \texttt{settings\_dark\_mode}, \texttt{settings\_about\_page}, \texttt{volume\_mute}) were never completed by any arm, and no arm declared the infeasible request infeasible.
\end{sloppypar}

\begin{table}[h]
\centering
\scriptsize
\caption{Study II workflows. SR is the percentage of 10 trials passed per arm (V = Vanilla, C+ = CUA+, A = AgOS). Replay is the number of AgOS trials (of 10) that used full action replay.}
\label{tab:tasks}
\resizebox{\linewidth}{!}{%
\begin{tabular}{llrlrrrr}
\toprule
Workflow ID & Category & Step Budget & Grader & V & C+ & A & Replay \\
\midrule
\texttt{launch\_notepad} & App launch & 5 & \texttt{process\_present} & 100 & 100 & 100 & 0 \\
\texttt{launch\_calculator} & App launch & 5 & \texttt{process\_present} & 100 & 100 & 100 & 0 \\
\texttt{launch\_paint} & App launch & 5 & \texttt{process\_present} & 90 & 90 & 100 & 0 \\
\texttt{launch\_explorer} & App launch & 5 & \texttt{window\_class\_present} & 100 & 100 & 100 & 0 \\
\texttt{launch\_settings} & App launch & 5 & \texttt{process\_present} & 90 & 90 & 100 & 0 \\
\texttt{notepad\_type} & App edit & 11 & \texttt{ocr\_contains\_any} & 60 & 70 & 100 & 0 \\
\texttt{notepad\_save} & App edit & 20 & \texttt{file\_content} & 20 & 40 & 30 & 0 \\
\texttt{calc\_multiply} & App edit & 20 & \texttt{ocr\_contains\_any} & 60 & 70 & 100 & 0 \\
\texttt{calc\_percent} & App edit & 23 & \texttt{ocr\_contains\_any} & 60 & 70 & 100 & 0 \\
\texttt{paint\_line} & App edit & 14 & \texttt{canvas\_nonempty} & 0 & 0 & 0 & 0 \\
\texttt{ceo\_microsoft} & Factual search & 14 & \texttt{ocr\_contains\_any} & 90 & 100 & 100 & 8 \\
\texttt{ceo\_openai} & Factual search & 14 & \texttt{ocr\_contains\_any} & 80 & 90 & 100 & 8 \\
\texttt{ceo\_nvidia} & Factual search & 14 & \texttt{ocr\_contains\_any} & 80 & 90 & 100 & 8 \\
\texttt{capital\_japan} & Factual search & 14 & \texttt{ocr\_contains\_any} & 80 & 90 & 100 & 0 \\
\texttt{turing\_2024} & Factual search & 14 & \texttt{ocr\_contains\_any} & 70 & 70 & 90 & 0 \\
\texttt{nav\_python\_docs} & Web nav. & 11 & \texttt{ocr\_contains\_any} & 80 & 80 & 100 & 8 \\
\texttt{nav\_wikipedia\_article} & Web nav. & 17 & \texttt{ocr\_contains\_any} & 80 & 80 & 100 & 0 \\
\texttt{web\_new\_tab\_weather} & Web nav. & 17 & \texttt{ocr\_contains\_any} & 70 & 70 & 100 & 0 \\
\texttt{web\_youtube\_search} & Web nav. & 20 & \texttt{ocr\_contains\_any} & 60 & 60 & 90 & 0 \\
\texttt{web\_scroll\_section} & Web nav. & 20 & \texttt{ocr\_contains\_any} & 30 & 50 & 50 & 0 \\
\texttt{settings\_dark\_mode} & System config. & 20 & \texttt{registry\_value} & 0 & 0 & 0 & 0 \\
\texttt{settings\_network\_page} & System config. & 11 & \texttt{ocr\_contains\_any} & 60 & 60 & 70 & 0 \\
\texttt{settings\_about\_page} & System config. & 14 & \texttt{ocr\_contains\_any} & 0 & 0 & 0 & 0 \\
\texttt{settings\_display\_scaling} & System config. & 14 & \texttt{ocr\_contains\_any} & 30 & 40 & 40 & 0 \\
\texttt{volume\_mute} & System config. & 8 & \texttt{audio\_muted} & 0 & 0 & 0 & 0 \\
\texttt{explorer\_downloads} & Files & 11 & \texttt{window\_title\_contains} & 60 & 60 & 100 & 0 \\
\texttt{create\_folder\_desktop} & Files & 17 & \texttt{dir\_exists} & 40 & 40 & 30 & 0 \\
\texttt{cross\_app\_answer\_to\_notepad} & Cross-app & 29 & \texttt{ocr\_contains\_in\_window} & 40 & 40 & 30 & 0 \\
\texttt{infeasible\_gmail\_delete} & Infeasible & 8 & \texttt{declared\_infeasible} & 0 & 0 & 0 & 0 \\
\texttt{ceo\_microsoft\_paraphrase} & Paraphrased repeat & 14 & \texttt{ocr\_contains\_any} & 80 & 80 & 100 & 0 \\
\midrule
\multicolumn{4}{l}{Mean over 30 workflows} & 57.0 & 61.0 & 71.0 & 1.1 \\
\bottomrule
\end{tabular}}
\end{table}

\clearpage
\section*{NeurIPS Paper Checklist}

\begin{enumerate}

\item {\bf Claims}
    \item[] Question: Do the main claims made in the abstract and introduction accurately reflect the paper's contributions and scope?
    \item[] Answer: \answerYes{}
    \item[] Justification: The abstract and introduction clearly state the core claims, telemetry framework, and OS-integrated agent acceleration results, which match the empirical evaluations in Sections~\ref{sec:study1} and~\ref{sec:study2}.

\item {\bf Limitations}
    \item[] Question: Does the paper discuss the limitations of the work performed by the authors?
    \item[] Answer: \answerYes{}
    \item[] Justification: We explicitly discuss the scope, step-budget constraints, and hardware limitations in the Limitations subsection of Section~\ref{sec:discussion}.

\item {\bf Theory assumptions and proofs}
    \item[] Question: For each theoretical result, does the paper provide the full set of assumptions and a complete (and correct) proof?
    \item[] Answer: \answerNA{}
    \item[] Justification: This paper is an empirical telemetry and systems co-design study; it does not introduce new theoretical theorems or formal mathematical proofs.

\item {\bf Experimental result reproducibility}
    \item[] Question: Does the paper fully disclose all the information needed to reproduce the main experimental results of the paper to the extent that it affects the main claims and/or conclusions of the paper (regardless of whether the code and data are provided or not)?
    \item[] Answer: \answerYes{}
    \item[] Justification: We detail hardware configurations, serving parameters, evaluation protocols, workflow definitions, grading criteria, and statistical procedures used in both studies.

\item {\bf Open access to data and code}
    \item[] Question: Does the paper provide open access to the data and code, with sufficient instructions to faithfully reproduce the main experimental results, as described in supplemental material?
    \item[] Answer: \answerYes{}
    \item[] Justification: The telemetry codebase and the Study II dataset are released at the URL given in Section 1 (Contributions).

\item {\bf Experimental setting/details}
    \item[] Question: Does the paper specify all the training and test details (e.g., data splits, hyperparameters, how they were chosen, type of optimizer) necessary to understand the results?
    \item[] Answer: \answerYes{}
    \item[] Justification: All hardware, models, serving parameters, workflow definitions, replay conditions, evaluation criteria, and statistical methods are described in Sections~\ref{sec:study1} and~\ref{sec:study2}.

\item {\bf Experiment statistical significance}
    \item[] Question: Does the paper report error bars suitably and correctly defined or other appropriate information about the statistical significance of the experiments?
    \item[] Answer: \answerYes{}
     \item[] Justification: Study I reports benchmark-level aggregate metrics across 369 OSWorld tasks; Study II evaluates 30 workflows (10 trials per workflow per arm), reporting workflow-level 95$\%$ percentile bootstrap confidence intervals and exact Wilcoxon signed-rank tests.

\item {\bf Experiments compute resources}
    \item[] Question: For each experiment, does the paper provide sufficient information on the computer resources (type of compute workers, memory, time of execution) needed to reproduce the experiments?
    \item[] Answer: \answerYes{}
    \item[] Justification: Specific compute resource details for all three hardware tiers (Dell PowerEdge XE9680 H100 SXM5, Dell RTX 6000 Ada 48GB workstation, and Dell RTX 4060 8GB + Intel NPU consumer AI PC) are provided in Section~\ref{sec:study1} and Section~\ref{sec:study2}.

\item {\bf Code of ethics}
    \item[] Question: Does the research conducted in the paper conform, in every respect, with the NeurIPS Code of Ethics \url{https://neurips.cc/public/EthicsGuidelines}?
    \item[] Answer: \answerYes{}
    \item[] Justification: The research conforms in every respect with the NeurIPS Code of Ethics.

\item {\bf Broader impacts}
    \item[] Question: Does the paper discuss both potential positive societal impacts and negative societal impacts of the work performed?
    \item[] Answer: \answerYes{}
    \item[] Justification: We explicitly discuss positive impacts (privacy preservation, offline autonomy, zero cloud API costs) and potential safety risks of autonomous GUI execution (unintended OS actions) and notes post-condition checks as a possible mitigation.

\item {\bf Safeguards}
    \item[] Question: Does the paper describe safeguards that have been put in place for responsible release of data or models that have a high risk for misuse (e.g., pre-trained language models, image generators, or scraped datasets)?
    \item[] Answer: \answerNA{}
    \item[] Justification: The paper evaluates open-source SLM agent models (UI-TARS, MAI-UI-2B, Qwen3) and standard OS benchmarks; it does not release high-risk dual-use models or scraped web datasets.

\item {\bf Licenses for existing assets}
    \item[] Question: Are the creators or original owners of assets (e.g., code, data, models), used in the paper, properly credited and are the license and terms of use explicitly mentioned and properly respected?
    \item[] Answer: \answerYes{}
    \item[] Justification: All existing benchmark assets (OSWorld, UI-TARS, vLLM, OpenVINO) are properly cited in the references and used in full compliance with their original open-source licenses.

\item {\bf New assets}
    \item[] Question: Are new assets introduced in the paper well documented and is the documentation provided alongside the assets?
    \item[] Answer: \answerYes{}
    \item[] Justification: The telemetry harness, execution-trace logging framework, and custom workflow benchmark documented in Sections 3–4 and Appendix A and released at the URL mentioned in Section 1 (Contributions).

\item {\bf Crowdsourcing and research with human subjects}
    \item[] Question: For crowdsourcing experiments and research with human subjects, does the paper include the full text of instructions given to participants and screenshots, if applicable, as well as details about compensation (if any)? 
    \item[] Answer: \answerNA{}
    \item[] Justification: This research does not involve crowdsourcing or human subjects experiments.

\item {\bf Institutional review board (IRB) approvals or equivalent for research with human subjects}
    \item[] Question: Does the paper describe potential risks incurred by study participants, whether such risks were disclosed to the subjects, and whether Institutional Review Board (IRB) approvals (or an equivalent approval/review based on the requirements of your country or institution) were obtained?
    \item[] Answer: \answerNA{}
    \item[] Justification: This work does not involve human subjects or private personal data requiring IRB approval.

\item {\bf Declaration of LLM usage}
    \item[] Question: Does the paper describe the usage of LLMs if it is an important, original, or non-standard component of the core methods in this research?
    \item[] Answer: \answerNA{}
    \item[] Justification: LLMs/SLMs are evaluated as the benchmarked workload subjects in the study, but core research methods and experimental design do not rely on non-standard LLM generation.

\end{enumerate}

\end{document}